\documentclass[conference]{IEEEtran}
\usepackage[T1]{fontenc}
\usepackage[utf8]{inputenc}
\usepackage{cite}
\usepackage{amsmath,amssymb,amsthm}
\usepackage{graphicx}
\usepackage{booktabs}
\usepackage{microtype}
\usepackage{url}
\newtheorem{theorem}{Theorem}
\newtheorem{corollary}[theorem]{Corollary}
\newtheorem{proposition}[theorem]{Proposition}

\newcommand{\R}{\mathbb{R}}
\newcommand{\T}{\mathcal{T}}
\newcommand{\tp}{^{\mathsf T}}
\DeclareMathOperator{\rank}{rank}
\DeclareMathOperator{\ran}{ran}
\DeclareMathOperator{\tr}{tr}

\begin{document}
\title{What Layer Imbalances Guarantee\\in Deep Linear Networks}
\author{
\IEEEauthorblockN{S M Abdulla Al Mamun}
\IEEEauthorblockA{Department of Computer Science,\\The University of Manchester, UK\\
abdulla5akash@gmail.com}
\and
\IEEEauthorblockN{Zarin Rafa Prapti}
\IEEEauthorblockA{University of the West of England,\\Bristol, UK\\
zarinrafaprapti@gmail.com}
\and
\IEEEauthorblockN{Mohd Ruhul Ameen}
\IEEEauthorblockA{Department of Computer Science,\\The University of Manchester, UK\\
mohdruhul.ameen@postgrad.manchester.ac.uk}}
\maketitle

\begin{abstract}
A deep linear network is a product of weight matrices. During gradient flow, the differences between the Gram matrices of neighboring layers never change. These differences are called layer imbalances, and they are fixed by the initialization. Min, Vidal and Mallada used them to give a lower bound on the training speed when the imbalances change sign at most once. They stated that this bound is optimal for three layers and conjectured the same for deeper networks. We prove the conjecture. We also show what the imbalances guarantee when the bound is zero. We find the smallest number of directions in which the network must respond, and sharp lower bounds on the products of the gains in these directions. A single network reaches all of these bounds at once. The result allows any layer widths and singular layers. Fixing the predictor can raise the number of guaranteed directions, but it raises the scalar bound only when the predictor has full rank. For squared loss, the scalar bound gives the exact worst-case relative loss at every time. For a separate three-layer certificate, we prove that it is positive with high probability under three Gaussian initializations. Exact computations on finite sets of networks agree with the results.
\end{abstract}


\section{Introduction}
A linear predictor can be trained as a product of several weight matrices. This model is called a deep linear network. Its output is linear in the input, but its training is not linear in the weights. Some directions are learned quickly, while others can stall~\cite{saxe,domine,wendin}.

The initialization has a lasting effect on this behavior. It sets the starting predictor. It also sets the differences between the Gram matrices of neighboring layers, and gradient flow keeps these differences constant~\cite{du,min22,min23}. We call them the \emph{layer imbalances}. They are known before training starts, so they are a natural source of guarantees about training.

\begin{figure}[t]
\centering
\includegraphics[width=\columnwidth]{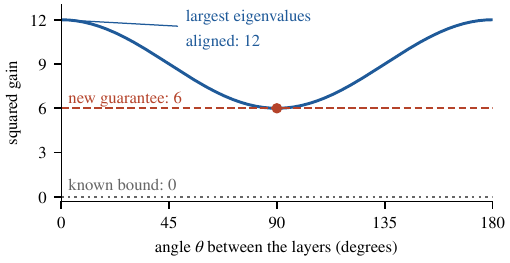}
\caption{A three-layer network with fixed imbalances. The squared gain of its only responding direction depends on the angle $\theta$ between the hidden layers. It never falls below 6, although the known bound is zero.}
\label{fig:example}
\end{figure}

Consider a small example with three layers, two inputs and one output. The last layer is zero. The first imbalance has eigenvalues 4 and 1, and the second has eigenvalues 2 and 0. The predictor has two directions. One of them may not respond to the gradient at all, so the known lower bound on the training speed is zero. But the other direction always responds. How strongly it responds depends on how the two hidden layers are turned relative to each other. Fig.~\ref{fig:example} shows this. If the largest eigenvalues are aligned, the squared gain is 12. If the layers are turned, the squared gain falls, but it never goes below 6. The network therefore has a real guarantee that the known bound does not show.

Min, Vidal and Mallada~\cite{min23} gave the known bound for imbalances that change sign at most once. They stated that it is optimal for three layers and conjectured the same for deeper networks. The question is whether the imbalances hold more information than the bound uses. For example, their eigenvectors or the layer widths could give a better guarantee. The same question appears in~\cite{minthesis}. We ask five questions:
\begin{itemize}
\item \textbf{RQ1.} Is the known bound the best possible?
\item \textbf{RQ2.} What is guaranteed when that bound is zero?
\item \textbf{RQ3.} What changes when the predictor is fixed?
\item \textbf{RQ4.} What does the bound say about the loss?
\item \textbf{RQ5.} Is the separate three-layer certificate usually positive at a random start?
\end{itemize}

We prove that the known bound is the best possible. We also give a sharp guarantee that still holds when this bound is zero. It tells how many directions must respond and how strong their gains are together. This helps researchers see what an initialization can and cannot promise about training.

\section{Related Work}
\textbf{From balanced to imbalanced layers.} The conservation of imbalances is a basic tool in the study of deep linear networks~\cite{menon,wendin}. If the layers start approximately balanced, gradient descent converges at a linear rate under further conditions~\cite{arora}. For two layers, the conservation law gives convergence rates that depend on the initialization~\cite{min22}. Min et al.~\cite{min23} extended the approach to many layers. They gave a lower bound for imbalances with one sign change, and a separate certificate for three layers without this condition. Both results give a safe rate. For more than three layers, they leave open whether a better rate can be proved from the same information.

\textbf{Exact dynamics.} Other work solves the training dynamics for particular initializations~\cite{domine,kunin}. Recent results give global rates for two layers~\cite{zhang} and local rates for discrete steps~\cite{xu}. These results describe particular settings. We instead ask for the worst case over all networks with the same imbalances.

\textbf{Geometry of the product map.} The ranks of partial products describe how the predictor can change when the weights change~\cite{trager,shewchuk}. We use the same rank identity, but we minimize over networks with given imbalances. Another line of work asks when the training of the predictor can be described without the weights~\cite{marcotte,tao}. In our setting, two networks can share both the predictor and the imbalances and still respond differently. Fang et al.~\cite{fang} study the smallest possible sharpness, the largest Hessian eigenvalue, over global minima. We study the smallest gains.

\textbf{Matrix tools.} Our proofs use classical results on interlacing eigenvalues, singular values of products, and majorization~\cite{bhatia,horn,marshall}. The known tools give inequalities. What was missing is a proof that one network, with the given imbalances, reaches all of them.

\section{Setting}
\subsection{Network and imbalances}
Let $L\ge2$ and let $h_0=n,h_1,\dots,h_L=m$ be the layer widths. Layer $i$ is a real matrix $W_i$ of size $h_{i-1}\times h_i$. The predictor is $F=W_1\cdots W_L$. Write $A_i=W_1\cdots W_{i-1}$ and $B_i=W_{i+1}\cdots W_L$ for the products before and after layer $i$. An empty product is an identity matrix.

Let $J$ be the differential of $F$ with respect to all weights. For a gradient $E$ in predictor space, define
\begin{equation}
\T(E)=JJ^*E=\sum_{i=1}^{L}A_iA_i\tp E\,B_i\tp B_i .
\label{eq:T}
\end{equation}
Under gradient flow on a loss $f(F)$, the predictor moves by $\dot F=-\T(\nabla f(F))$. For squared loss, the eigenvalues of $\T$ are therefore the instantaneous rates. We call them \emph{squared gains}. A large squared gain means that a small weight change is enough to move the predictor in that direction.

The imbalances are
\begin{equation}
D_i=W_i\tp W_i-W_{i+1}W_{i+1}\tp,\qquad 1\le i<L .
\label{eq:D}
\end{equation}
They are constant during gradient flow. We fix the whole list $D=(D_1,\dots,D_{L-1})$ and minimize over all networks that have it.

\subsection{One sign change}
As in~\cite{min23}, we assume that there is a \emph{pivot} layer $p$ with
\begin{equation}
D_i\succeq0\ (i<p),\qquad D_i\preceq0\ (i\ge p).
\label{eq:sign}
\end{equation}
Let $\lambda_1(\cdot)\ge\lambda_2(\cdot)\ge\cdots$ denote eigenvalues in decreasing order. For positive semidefinite matrices, we add zeros after the last eigenvalue. The known bound is
\begin{equation}
\beta=\prod_{i=1}^{p-1}\sum_{j=i}^{p-1}\lambda_n(D_j)\;\prod_{i=p}^{L-1}\sum_{j=p}^{i}\lambda_m(-D_j).
\label{eq:beta}
\end{equation}
It satisfies $\lambda_{nm}(\T)\ge\beta$. In the example of Fig.~\ref{fig:example}, $\beta=0$.

\section{The Guaranteed Gains}
\subsection{How to compute the guarantee}
We first give the rule for the layers to the left of the pivot. Let $\ell=p-1$, and let $c_i=\min_{0\le j\le i}h_j$ be the number of dimensions that can pass from the input to position $i$. Let $r=\rank D_\ell$. For $1\le a\le r$, set
\begin{equation}
\begin{aligned}
u_{\ell a}&=\lambda_a(D_\ell),\quad u_{ia}=\lambda_{c_i-r+a}(D_i)\ (i<\ell),\\
s_{ia}&=\textstyle\sum_{j=i}^{\ell}u_{ja},\qquad x_a=\prod_{i=1}^{\ell}s_{ia}.
\end{aligned}
\label{eq:rule}
\end{equation}
The imbalance next to the pivot gives its positive eigenvalues. Every earlier imbalance gives the \emph{last} $r$ of its first $c_i$ eigenvalues. If there is no layer on the left, then $r=n$ and every $x_a=1$. The right side follows the same rule on the transposed and reversed network. It gives a count $r'$ and a list $y$.

\begin{figure}[t]
\centering
\includegraphics[width=.86\columnwidth]{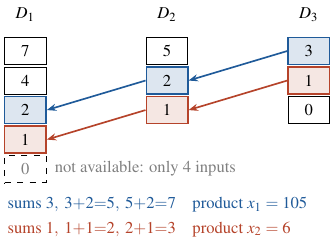}
\caption{The rule in \eqref{eq:rule} for widths $4,5,3,3$. Each box is an eigenvalue. The two colored paths give the list $x=(105,6)$.}
\label{fig:rule}
\end{figure}

Fig.~\ref{fig:rule} shows the rule for widths $4,5,3,3$. Two eigenvalues of $D_3$ are positive, so there are two paths. Each path adds eigenvalues from right to left and then multiplies the sums. The last eigenvalue of $D_1$ is not used, because only four dimensions are available.

\subsection{Main theorem}
For a positive list $v$, let $\pi_k(v)$ be the product of its $k$ smallest entries. Let $\lambda_{1:R}$ be the $R$ largest eigenvalues.

\begin{theorem}[Sharp guarantee]\label{thm:main}
Symmetric matrices satisfying \eqref{eq:sign} are the imbalances of some network if and only if $\rank D_i\le c_i$ on the left and the reversed conditions hold on the right. In that case, let $R=rr'$ and let $z$ be the list of all products $x_ay_b$. Every network with these imbalances satisfies $\rank J\ge R$ and
\begin{equation}
\pi_k\bigl(\lambda_{1:R}(\T)\bigr)\ge\pi_k(z),\qquad 1\le k\le R .
\label{eq:main}
\end{equation}
One network has rank exactly $R$ and positive squared gains exactly $z$. It reaches all these bounds at once.
\end{theorem}

\begin{corollary}[The conjecture]\label{cor:conj}
For every feasible $D$, the minimum of $\lambda_{nm}(\T)$ over all networks with imbalances $D$ equals $\beta$.
\end{corollary}
\begin{proof}
If $R=nm$, then $r=n$ and $r'=m$. The smallest entry of $z$ is then $\beta$, and Theorem~\ref{thm:main} with $k=1$ gives the claim. If $R<nm$, the network in the theorem has a zero eigenvalue. One imbalance next to the pivot then has too small a rank, so $\beta=0$ as well.
\end{proof}

This answers RQ1 and RQ2. The number $R$ counts the directions that must respond. The product $\pi_k(z)$ also has a direct meaning. Consider $k$ orthonormal small changes of the predictor, chosen inside the $R$ strongest directions. The volume of the smallest weight changes that produce them is at most $\pi_k(z)^{-1/2}$. The theorem does not say which directions these are, and it does not bound each gain separately.

\subsection{Proof}
\begin{figure}[t]
\centering
\includegraphics[width=.80\columnwidth]{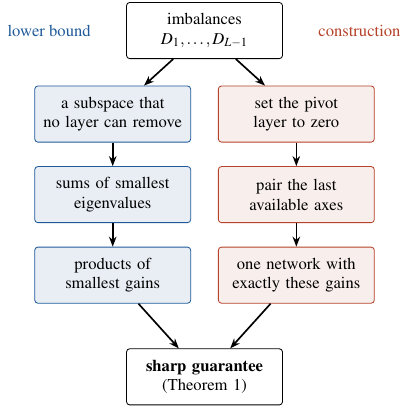}
\caption{Structure of the proof of Theorem~\ref{thm:main}. The left side shows that no network can do worse. The right side builds a network that reaches the bound.}
\label{fig:proof}
\end{figure}

Fig.~\ref{fig:proof} shows the two halves of the proof.

\emph{A subspace that survives.} For $i<p$, we have $W_i\tp W_i=D_i+W_{i+1}W_{i+1}\tp$, and both terms are positive semidefinite. Hence $W_i$ is injective on $\ran W_{i+1}$, and $H_i=\ran W_i\tp$ contains the range of $D_i$. Ranks do not increase toward the pivot, so $\dim H_i\le c_i$. This proves that the rank conditions are necessary. Start from $S_\ell=\ran D_\ell$ and move outward by $S_{i-1}=W_iS_i$. Every $S_i$ has dimension $r$. Let $C_i:S_i\to S_{i-1}$ be the restriction of $W_i$, and let $K_i$ be the compression of $D_i$ to $S_i$. Then
\begin{equation}
C_\ell\tp C_\ell\succeq K_\ell,\qquad C_i\tp C_i\succeq K_i+C_{i+1}C_{i+1}\tp\ (i<\ell).
\label{eq:rec}
\end{equation}
Interlacing inside $H_i$ gives $\lambda_a(K_i)\ge u_{ia}$.

\emph{From sums to products.} Let $b_k(v)$ be the sum of the $k$ smallest entries of $v$. For eigenvalues, $b_k$ is the smallest trace on a $k$-dimensional subspace, so it is superadditive. By \eqref{eq:rec} and induction, $b_k(\lambda(C_i\tp C_i))\ge b_k(s_{i\cdot})$ for all $k$. The same comparison holds for products. To see this, note that for a list $v$ of size $d$,
\[
\textstyle\sum_a\min(v_a,t)=\min_{0\le j\le d}\{b_j(v)+(d-j)t\}.
\]
On the finitely many values involved, the logarithm is a constant plus a nonnegative combination of a linear term and such truncations. Hence $\pi_k(\lambda(C_i\tp C_i))\ge\pi_k(s_{i\cdot})$. The smallest factor by which a map expands $k$-dimensional volume is the product of its $k$ smallest singular values~\cite{horn}. These factors multiply under composition, so
\begin{equation}
\pi_k\bigl(\lambda_{1:r}(A_pA_p\tp)\bigr)\ge\prod_{i=1}^{\ell}\pi_k(s_{i\cdot})=\pi_k(x).
\label{eq:left}
\end{equation}
The last step holds because every list $s_{i\cdot}$ is decreasing, so the same $k$ positions are smallest in each list. The same argument gives $\pi_k(y)$ on the right.

\emph{Both sides together.} The pivot term in \eqref{eq:T} has eigenvalues $\lambda_a(A_pA_p\tp)\lambda_b(B_p\tp B_p)$. Take any $k$ cells of the leading $r\times r'$ part of this table. Fix the number of cells in each column and use \eqref{eq:left} to replace the first factor by $x$. Then fix the number in each row and replace the second factor by $y$. The product is at least $\pi_k(z)$. The other terms in \eqref{eq:T} are positive semidefinite and can only increase the eigenvalues. This proves \eqref{eq:main}.

\emph{A network that reaches the bound.} Set $W_p=0$. On the left, choose an eigenbasis of each $D_i$ and keep its first $c_i$ axes. Mark the $r$ positive axes at $\ell$ and the last $r$ kept axes at every earlier position. Working outward, let $W_i$ map the kept axes one to one into the kept axes at $i-1$, and pair the marked axes in order. This is possible because $c_{i-1}\ge c_i$. Scale each axis by the square root of its entry in $D_i+W_{i+1}W_{i+1}\tp$, which is diagonal by induction. The imbalances are then exactly $D_i$, and the marked squared scales are $s_{ia}$. Only marked axes pass through the whole left side. Build the right side in the same way. Every term in \eqref{eq:T} except the pivot term contains $W_p=0$, and the pivot term has positive eigenvalues exactly $z$.\hfill$\blacksquare$

\section{When the Predictor Is Fixed}
The construction above uses a zero pivot, so its predictor is zero. In practice the network may start from a useful predictor. We now fix the predictor as well. Write $a_+=\max(a,0)$.

\begin{theorem}[Fixed predictor]\label{thm:fixed}
Let $D$ be feasible and let $F_0$ have rank $s$. A network with imbalances $D$ and predictor $F_0$ exists if and only if $s\le\min_ih_i$. In that case the smallest rank of $J$ is
\begin{equation}
s(n+m-s)+(r-s)_+(r'-s)_+ .
\label{eq:fixed}
\end{equation}
The minimum of $\lambda_{nm}(\T)$ equals $\beta$ if $s<\min(n,m)$. It is strictly larger than $\beta$ if $s=\min(n,m)$.
\end{theorem}
\begin{proof}
Let $X$ be the column space of $A_p$ and $Y$ the row space of $B_p$. Let $U$ and $V$ be the column and row spaces of $F_0$. The injections used above give $\dim X\ge r$, $\dim Y\ge r'$ and $\rank W_p=s$. The image of $J$ is
\begin{equation}
U\otimes\R^m+\R^n\otimes V+X\otimes Y ,
\label{eq:image}
\end{equation}
which has dimension $s(n+m-s)+(\dim X-s)(\dim Y-s)$. This is a case of the rank identity in~\cite[Lemma~3]{trager}, and it gives the lower bound.

For equality, send $s$ paths through the first $s$ kept axes on both sides. Use the singular vectors of $F_0$ at the two ends. Give path $j$ a positive pivot weight $q_j$ and set the other pivot entries to zero. Let $d_{ij}$ be the sum of the imbalances along path $j$ from layer $i$ to the pivot. The weight must solve
\begin{equation}
\sigma_j(F_0)=q_j\prod_{i\ne p}\sqrt{d_{ij}+q_j^2}.
\label{eq:path}
\end{equation}
The right side grows continuously from zero to infinity, so a solution exists. The ranks next to the pivot are then $\max(r,s)$ and $\max(r',s)$, which gives \eqref{eq:fixed}.

Now let $s<\min(n,m)$. If $\beta=0$, then \eqref{eq:fixed} is less than $nm$ and the minimum is zero. If $\beta>0$, pair all axes in order. The last axis on each side is not touched by any $q_j$, and its outer product is an eigenvector with eigenvalue $\beta$.

Finally let $s=n\le m$; the case $s=m$ is symmetric. If $\beta=0$, \eqref{eq:image} is the whole space, so $\lambda_{nm}(\T)>0$. Let $\beta>0$. If $p>1$, then $W_pW_p\tp$ is positive definite on $H_\ell$. The first inequality in \eqref{eq:rec} is then strict, and so is the bound. If $p=1$, the term $i=2$ in \eqref{eq:T} is positive definite and adds a strict increase. The set of networks with given $D$ and $F_0$ is closed. It is also bounded. Otherwise, rescaling a sequence of growing networks would give a limit with equal neighboring Gram matrices, a nonzero layer and a zero product, which is impossible. Hence the minimum is reached, and it is larger than $\beta$.
\end{proof}

\begin{figure}[t]
\centering
\includegraphics[width=\columnwidth]{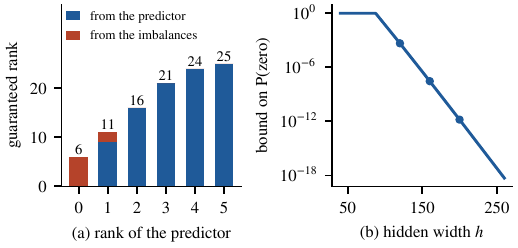}
\caption{(a) Smallest rank of $J$ from \eqref{eq:fixed} for $n=m=5$, $r=3$, $r'=2$. (b) The bound of Theorem~\ref{thm:gauss} on the probability of a zero certificate, for $n=5$, $m=1$. The bound says nothing for small widths, then falls quickly.}
\label{fig:pred}
\end{figure}

The first term in \eqref{eq:fixed} counts directions that any rank-$s$ predictor provides. The second term is the extra contribution of the imbalances. Fig.~\ref{fig:pred}(a) shows an example with $n=m=5$, $r=3$ and $r'=2$. The guaranteed rank grows from 6 at a zero predictor to 16 at rank two. From rank two on, the predictor explains all of it.

Several directions can share the slowest rate. Fixing the predictor can reduce their number even when it does not change the rate.

\begin{proposition}[Number of slowest directions]\label{prop:mult}
Let $\beta>0$. Let $t_i$ be the multiplicity of $\lambda_n(D_i)$ among the first $n$ eigenvalues of $D_i$, and let $t=\min_{i<p}t_i$, with $t=n$ if the left side is empty. Define $t'$ in the same way on the right, with default $m$. Over all networks with imbalances $D$ and a predictor $F_0$ of rank $s$, the largest possible multiplicity of $\beta$ as an eigenvalue of $\T$ is $\min(t,n-s)\min(t',m-s)$.
\end{proposition}
\begin{proof}
The pivot term in \eqref{eq:T} is at least $\beta I$. A direction with rate $\beta$ therefore lies in the lowest eigenspace of the pivot term, and all other terms send it to zero. That eigenspace is the product of a left and a right eigenspace. Take a vector $v$ in the left one, and move it through the layers by $C_1\tp,C_2\tp,\dots$. Its squared norm grows by at least $s_{in}>0$ at step $i$, and the total growth equals the product of these numbers. So equality holds at every step. By \eqref{eq:rec}, the moved vector lies in the lowest eigenspace of $K_i$, which has dimension $t_i$. Next to the pivot, it must also be sent to zero by $W_p\tp$, which leaves $n-s$ dimensions. If $p=1$, the term $i=2$ gives the same limit $n-s$. The right side is symmetric. This proves the upper bound. Pairing all axes in order, as in Theorem~\ref{thm:fixed}, reaches it.
\end{proof}

For example, take three square layers of size three with $D_1=\mathrm{diag}(4,1,1)$ and $-D_2=2I$. The smallest squared gain is 2 for predictors of rank zero, one and two. But at most 6, 4 and 1 directions share it.

\section{What the Bound Says About the Loss}
The bound $\beta$ describes one moment. The network that reaches it may leave this worst state during training. We therefore ask whether $\beta$ is still sharp over time. Let $f(F)=\tfrac12\|F-Y\|_F^2$.

\begin{theorem}[Worst-case loss]\label{thm:loss}
Gradient flow exists for all $t\ge0$. Over all starting networks with imbalances $D$ and all targets $Y$ with positive initial loss,
\[
\sup\frac{f(F(t))}{f(F(0))}=e^{-2\beta t}\qquad\text{for every }t\ge0 .
\]
\end{theorem}
\begin{proof}
By \eqref{eq:T} and conservation, $\dot f\le-2\beta f$. The predictor stays bounded, and so do the weights by the argument in Theorem~\ref{thm:fixed}. The flow therefore exists for all time, and the ratio is at most $e^{-2\beta t}$. If $\beta=0$, start at the network of Theorem~\ref{thm:main} and choose a nonzero target in the kernel of $\T$. Nothing moves, and the ratio stays one.

If $\beta>0$, start at the same network and choose a target of size $\epsilon$ along the last axes. Only one entry $q$ of the pivot and the other entries on its path change. With initial squared scales $c_i^\circ$ on the path, put $P(q)=\prod_{i\ne p}\sqrt{c_i^\circ+q^2}$ and let $e=\epsilon-qP(q)$ be the error. Then $P(0)^2=\beta$, $\dot q=P(q)e$ and
\[
\dot e=-P(q)\bigl(P(q)+qP'(q)\bigr)e .
\]
Since $0\le q\le\epsilon/\sqrt\beta$, the rate tends to $\beta$ uniformly as $\epsilon\to0$. The ratio at time $t$ then tends to $e^{-2\beta t}$.
\end{proof}

This answers RQ4 for continuous time. The worst case is approached by targets that are very close to the starting predictor. The result does not give a step size for discrete gradient descent.

\section{A Certificate at Random Initialization}
Theorem~2 of~\cite{min23} gives a different certificate $\Delta_*$ for three layers. It does not need the sign condition~\eqref{eq:sign}. The authors conjectured that it is positive for most random starts. We study this for Gaussian weights with $h_1=h_2=h\ge\max(n,m)$.

Let $a_i$ and $b_i$ be the decreasing eigenvalues of $-D_1$ and $D_2$, with value $+\infty$ for nonpositive indices. Put $c_i=\max(0,a_i,b_i)$, $d_i=(c_i-a_{i+1-n})_+$ and $e_i=(c_i-b_{i+1-m})_+$. Let $g$ be the joined list of all $d_i$ and $e_i$. The certificate of~\cite{min23} can then be written as
\begin{equation}
\Delta_*=\sum_ic_i(d_i+e_i)+\sum_{j<k}g_jg_k .
\label{eq:cert}
\end{equation}
All terms are nonnegative. If $-D_1$ has $n$ negative eigenvalues and $D_2$ has $m$, then $d_h>0$ and $e_h>0$, so $\Delta_*>0$. It is therefore enough to count negative eigenvalues.

\begin{theorem}[Gaussian initialization]\label{thm:gauss}
Let all weights be independent, centered and normal, with standard deviation $\sigma_i>0$ in layer $i$ and $\sigma_1,\sigma_3\ge\sigma_2$. Let $z_0=81/200$ and $\rho=r/(h+r)$. Put $b_h(r)=1$ if $\rho\ge z_0$, and otherwise
\[
b_h(r)=\min\Bigl\{1,\;21^r\Bigl(\frac{z_0}{\rho}\Bigr)^{r/2}\Bigl(\frac{1-z_0}{1-\rho}\Bigr)^{h/2}\Bigr\}.
\]
Then $P(\Delta_*=0)\le b_h(n)+b_h(m)$. For fixed $n,m$, this tends to zero exponentially in $h$. Moreover, $P(\Delta_*\ge t^2h^2\sigma_2^4)\to1$ for every $0<t<1/2$.
\end{theorem}
\begin{proof}
Larger outer scales can only add negative eigenvalues, so take equal scales. After scaling, each side compares $G\tp G$ with $X\tp X$, where $G$ is $h\times h$ and $X$ is $r\times h$, both standard normal. The matrix $G\tp G-X\tp X$ has $r$ negative eigenvalues if $X(G\tp G+X\tp X)^{-1}X\tp\succ\tfrac12I$. The matrix on the left is a block of the projection onto the columns of the stacked matrix $[G;X]$. Its complement $Q$ is a uniformly random projection of rank $r$ in $\R^{h+r}$. Failure requires a unit vector $v$ in the last $r$ coordinates with $\|Qv\|\ge1/\sqrt2$. Cover this sphere by at most $21^r$ points at distance $1/10$. One of these points then has squared projection at least $(9/10)^2/2=z_0$. For a fixed point, the squared projection is distributed as $\chi^2_r/(\chi^2_r+\chi^2_h)$ with independent terms. The exponential Markov inequality gives the last two factors of $b_h(r)$. A union bound over the points and the two sides gives the first claim.

For the second claim, let $H=G\tp G/h$. The Marchenko--Pastur law~\cite{mp} gives $\tr(H+tI)^{-1}/h\to(\sqrt{1+4/t}-1)/2$, which is larger than one for $t<1/2$. For fixed $r$, the matrix $X(H+tI)^{-1}X\tp/h$ tends to this value times $I$. Hence $G\tp G-X\tp X$ has $r$ eigenvalues below $-th$ with probability tending to one. Then $d_h$ and $e_h$ both exceed $th\sigma_2^2$, and their product appears in \eqref{eq:cert}.
\end{proof}

The theorem covers the three Gaussian initializations used in~\cite{min23}. Their variance triples are $(1,1,1)$, $(1/n,1/h,1/h)$ and $(1/h,1/h,1/m)$. Fig.~\ref{fig:pred}(b) shows the bound for $n=5$ and $m=1$. It gives no information at $h=80$, but at $h=200$ it is below $1.54\times10^{-12}$.

The probability is not exactly zero at finite width. If $\max(n,m)\ge2$, there is an open set of weights with $\Delta_*=0$. For $n\ge2$ and $m=1$, one such set is found near a diagonal middle layer with distinct positive entries and very small outer layers. A zero certificate does not mean that training stops. It only means that this certificate gives no guarantee.

\section{Exact Checks}
The proofs do not depend on experiments. We used exact arithmetic to look for mistakes in the statements and to test two simpler rules that one might expect to hold. The \emph{leading rule} uses the largest eigenvalues at every layer in place of the last available ones. The \emph{sum rule} claims that the sum of the $R$ largest squared gains is at least $\sum_iz_i$.

\begin{table}[t]
\caption{Exact comparisons with Theorem~\ref{thm:main}. No network violates the bound. A match is a network with rank $R$ that reaches all bounds.}
\label{tab:panels}
\centering
\setlength{\tabcolsep}{4.5pt}
\begin{tabular}{@{}lrrrr@{}}
\toprule
Test set & Networks & Products & Violations & Matches\\
\midrule
Five layers, width three & 86\,400 & 345\,600 & \textbf{0} & 7\,854\\
Unequal widths & 6\,480 & 10\,800 & \textbf{0} & 774\\
Rotated layers & 208 & 364 & \textbf{0} & 4\\
\bottomrule
\end{tabular}
\end{table}

\begin{table}[t]
\caption{Five-layer test by guaranteed rank $R$. The two simpler rules fail in many networks. The proved bound never fails.}
\label{tab:census}
\centering
\setlength{\tabcolsep}{4pt}
\begin{tabular}{@{}rrrrrr@{}}
\toprule
$R$ & Imbalance lists & Networks & Matches & Leading fails & Sum fails\\
\midrule
0 & 19 & 16\,416 & 4\,104 & 0 & 0\\
1 & 4 & 3\,456 & 96 & 776 & 0\\
2 & 12 & 10\,368 & 240 & 2\,316 & 48\\
3 & 16 & 13\,824 & 768 & 2\,304 & 384\\
4 & 9 & 7\,776 & 150 & 1\,784 & 78\\
6 & 24 & 20\,736 & 960 & 3\,528 & 912\\
9 & 16 & 13\,824 & 1\,536 & 0 & 1\,920\\
\midrule
All & 100 & 86\,400 & 7\,854 & \textbf{10\,708} & \textbf{3\,342}\\
\bottomrule
\end{tabular}
\end{table}

\textbf{Test sets.} The first set has five layers of width three. The outer imbalances have eigenvalues $(2,1,0)$. Each inner one takes all ten decreasing triples from $\{0,1,2\}$. For each of the 100 lists we tried four pivot choices and all $6^3$ orders of the axes. The second set has four layers of unequal widths, and it tests the role of the available dimensions $c_i$. The third set turns the layers by rational angles, so that neighboring Gram matrices need not commute.

\textbf{Results.} Table~\ref{tab:panels} shows that no network violates the bound. All 100 lists in the first set and all 108 in the second have at least one network that reaches every bound. The rotated set reaches the bounds for only 4 of its 16 pairs of spectra. The reason is that its angles do not include zero. We tested the 12 missing pairs at angle zero afterwards, and they reach the bounds.

Table~\ref{tab:census} shows why the exact rule matters. The leading rule fails in 10\,708 networks and the sum rule in 3\,342. At $R=9$, the first set also agrees with Theorem~\ref{thm:fixed}. All 3\,456 networks with a full-rank predictor have a smallest squared gain above $\beta$. Among the 6\,912 networks with a nonzero predictor of lower rank, 1\,296 reach $\beta$.

\textbf{Same information, different gains.} The imbalances do not determine the gains. We found two networks with rational weights that have the same imbalances. Their smallest squared gains are $4$ and $(868-48\sqrt{181})/25\approx8.89$.

\textbf{Formal checks.} Parts of the argument were also checked in Lean~4~\cite{lean}. These parts are the scalar case at any depth, the inequalities for choosing eigenvalues, the rank recurrence, and the step that combines the two sides. The full matrix and probability proofs are not formalized.

\section{Discussion}
Table~\ref{tab:answers} collects the answers to the five questions.

\begin{table}[t]
\caption{Answers to the research questions.}
\label{tab:answers}
\centering
\setlength{\tabcolsep}{4pt}
\begin{tabular}{@{}lp{.60\columnwidth}l@{}}
\toprule
Question & Answer & Result\\
\midrule
RQ1 & Yes. A network reaches the known bound for every feasible list of imbalances. & Cor.~\ref{cor:conj}\\
RQ2 & At least $R=rr'$ directions respond, with sharp products of gains. & Thm.~\ref{thm:main}\\
RQ3 & More directions are guaranteed. The slowest rate improves only at full rank. & Thm.~\ref{thm:fixed}\\
RQ4 & It is the exact worst-case rate at every time, for squared loss. & Thm.~\ref{thm:loss}\\
RQ5 & Yes, for wide layers and the three Gaussian initializations. & Thm.~\ref{thm:gauss}\\
\bottomrule
\end{tabular}
\end{table}

\textbf{What an initialization can promise.} The known bound is the best single number that the imbalances can give. But a zero bound does not mean that nothing is guaranteed. The rank $R$ and the products $\pi_k(z)$ separate a network that may be frozen from one with a large responsive subspace. Both have $\beta=0$.

\textbf{Why the last available eigenvalues matter.} A network can turn its layers so that strong directions of one layer meet weak directions of the next. This is why matching the largest eigenvalues is too optimistic. But a narrow layer limits how far this can go, and the numbers $c_i$ measure this limit.

\textbf{Limitations.} The main theorem needs linear layers and one sign change. It counts directions, but their identity can change during training. If $\beta=0$, we have no uniform rate on a fixed subspace. For a fixed full-rank predictor, we prove that the minimum is larger than $\beta$, but we do not know its exact value. The Gaussian result needs independent entries and equal hidden widths. All statements are for gradient flow, not for finite steps or nonlinear networks.

\section{Conclusion}
Layer imbalances are fixed at the start and stay fixed during gradient flow. We asked how much they can guarantee about training. For imbalances with one sign change, the bound of Min, Vidal and Mallada is the best possible, and it also gives the exact worst-case loss over time. When this bound is zero, the imbalances still guarantee a number of responding directions and the products of their gains, and one network shows that this guarantee is sharp. The main open question is the exact minimum for a fixed full-rank predictor. An answer would show how much a good starting predictor adds to what the imbalances already promise.

\section*{Acknowledgment}
Generative AI tools were used extensively in this work. They were used to select the questions, search the literature, develop the results and proofs, write and run the code and the formal checks, and draft and revise the text and figures.

\end{document}